\documentclass{article}

\usepackage{microtype}
\usepackage{graphicx}
\usepackage{subcaption}
\usepackage{booktabs} 

\usepackage{hyperref}

\usepackage[preprint]{icml2026}

\usepackage{amsmath}
\usepackage{amssymb}
\usepackage{mathtools}
\usepackage{amsthm}
\usepackage{multirow}
\usepackage{caption}
\usepackage{subcaption}

\usepackage[capitalize,noabbrev]{cleveref}

\theoremstyle{plain}
\newtheorem{theorem}{Theorem}[section]
\newtheorem{proposition}[theorem]{Proposition}

\theoremstyle{definition}

\theoremstyle{remark}

\usepackage[textsize=tiny]{todonotes}

\icmltitlerunning{Draft Sparse Attention for Parallel Speculative Decoding}

\begin{document}

\twocolumn[
  \icmltitle{Draft Sparse Attention for Parallel Speculative Decoding
  }

  \begin{icmlauthorlist}
    \icmlauthor{Ze Feng}{seu,baidu}
    \icmlauthor{Sen Yang}{baidu}
    \icmlauthor{Tengfei Yu}{baidu}
    \icmlauthor{Lei Xiong}{baidu}
    \icmlauthor{Guibin Wang}{baidu}
    \icmlauthor{Wankou Yang}{seu}
  \end{icmlauthorlist}

  \icmlaffiliation{seu}{Southeast University}
  \icmlaffiliation{baidu}{Baidu Inc.}

  \icmlcorrespondingauthor{Wankou Yang}{wkyang@seu.edu.cn}
  \icmlkeywords{Machine Learning, ICML}

  \vskip 0.3in
]

\printAffiliationsAndNotice{} 

\begin{abstract}
  Parallel speculative decoding accelerates autoregressive generation through drafting and verification. 
  However, the drafting latency still increases with context length.
  Although the common solution, Sliding Window Attention, could address this computational overhead, it may discard long-range information and reduce the acceptance length. 
  In this work, we propose DSparse, a target-aligned sparse attention mechanism for efficient parallel drafting. 
  With our designed Attention Reconstruction strategy, DSparse accurately recovers the attention weights already computed in the target model, eliminating the need for an additional indexer.
  Based on the reconstructed attention weights, we select the Top-\(K\) most relevant context to sever as the sparse Key and Value in the draft model, reducing KV cache transfer overhead and drafting latency.
  We also introduce local enhancement to take over local dependency modeling, allowing sparse attention to focus on long-range context retrieval.
  Experiments on DFlash and DSpark demonstrate that DSparse could achieve higher acceptance lengths than SWA and LongSpark, even outperforming the native full-attention baseline, validating the effectiveness of our approach.
\end{abstract}

\section{Introduction}
Large language models (LLMs) typically contain billions or even hundreds of billions of parameters. 
During the decoding phase, generating each token requires a forward pass through the model, resulting in substantial computational costs.
To address this issue, speculative decoding has been proposed as an effective inference acceleration framework~\cite{leviathan2023fast,reject-sampling}. 
In this framework, a draft model (the smaller language model) first proposes a sequence of candidate tokens, which are then verified by the target model (the larger model).
Through the verification process, speculative decoding accepts a consecutive prefix of the candidate tokens.
Following the rejection-sampling strategy~\cite{reject-sampling}, speculative decoding preserves the target model's output distribution while accelerating inference.

Recent advances in speculative decoding have increasingly explored parallel drafting, with DFlash~\cite{dflash} and DSpark~\cite{dspark} as representative examples.
These approaches employ a parallel drafting backbone to predict multiple candidate tokens in a single forward pass, substantially reducing the sequential overhead of draft generation.
However, the draft model still needs to incorporate complete context inherited from the target model, making its computational cost sensitive to the context length.
This issue becomes particularly pronounced in long-context applications, such as retrieval-augmented generation (RAG) and agentic workflows. 
A common approach to mitigating this overhead is to employ Sliding Window Attention (SWA) in the draft model, restricting each query to a local window of recent context.
Although keeping drafting latency nearly constant as the context length increases, our preliminary analysis shows that SWA reduces the acceptance length.
This trade-off motivates the development of a more efficient attention mechanism that can effectively leverage long-range contextual information while maintaining low drafting latency, providing a better alternative to SWA for speculative decoding.

Inspired by DeepSeek Sparse Attention (DSA)~\cite{dsa}, sparse attention provides a promising solution by dynamically selecting the most relevant Key and Value for each query. 
By restricting the subsequent attention computation to the selected entries, it reduces computational overhead while preserving model inference quality.
However, adopting DSA typically involves a multi-stage training pipeline: (1) obtaining a pretrained model with the vanilla full attention; (2) freezing the model parameters and training an additional indexer to approximate the attention distributions of the full attention; and (3) using the trained indexer to select Key/Value and further training the model to adapt to the resulting sparse attention pattern.
This multi-stage pipeline introduces substantial training complexity and overhead, making DSA less practical to integrate into draft models.

In this work, we propose DSparse, a target-aligned sparse attention mechanism designed for draft models in speculative decoding.
Our key insight is that the target model's attention provides valuable signals for identifying significant context. 
Since the draft model inherits the context from the target model, we can naturally leverage the attention already computed by the target model to select the most relevant context.
We term it \textbf{target-aligned sparsification}, which avoids introducing an additional indexer.
A practical challenge, however, is that efficient attention kernels, such as FlashAttention~\cite{flashattention}, do not explicitly materialize the global attention weights.
To address this issue, we develop an \textbf{attention reconstruction algorithm} that accurately recovers the attention weights with negligible additional computational overhead, while remaining fully compatible with these optimized attention operators.
Furthermore, we employ \textbf{local enhancement} within block to capture local dependencies that would otherwise be modeled by the attention layers. 
By decoupling local dependency modeling from sparse attention, our design allows sparse attention to focus on long-range contextual information, thereby simplifying its optimization and training.

We evaluate the proposed method on two representative draft models DFlash and DSpark, with two different scales language model as the target model.
Across multiple benchmarks covering mathematics, coding, and chat, DSparse achieves an acceptance length that significantly exceeds that of the common solution SWA, and also surpasses LongSpark, a fixed-cost parallel efficient drafter.
In addition, we also evaluate the acceptance length and speedup on the long-context coding benchmar CodeSpan, as the In-Context Learning task in HELMET benchmark. 
Our experimental results demonstrate that, across varying levels of concurrent requests, DSparse outperform both SWA and the native full-attention baseline on these two key metrics.
We hope our work could accelerate the landing of parallel speculative decoding for long-context scenarios in real-world applications.

\section{Related Work}
\subsection{Speculative Decoding}
Speculative decoding relies on a lightweight drafter to propose candidate tokens, which are subsequently verified by the target model.
The EAGLE series~\cite{eagle,eagle2,eagle3} improve autoregressive drafting by exploiting target-model representations: EAGLE~\cite{eagle} and EAGLE-2~\cite{eagle2} perform feature-level prediction, while EAGLE-3~\cite{eagle3} shifts to direct token prediction with multi-layer feature fusion.
Despite these advances, drafting remains autoregressive, incurring sequential overhead as the draft length increases.
To alleviate the sequential bottleneck, recent studies have explored parallel drafting architectures.
DFlash~\cite{dflash} introduces block-diffusion drafting to generate an entire block of candidate tokens in a single forward pass, while DFlare further enhances this architecture through layer-wise fusion of target-model representations.
D-PACE~\cite{dpace} dynamically adjusts position-wise loss weights based on the expected acceptance length, whereas Draft-OPD~\cite{draftopd} employs on-policy distillation and error-position replay to mitigate the discrepancy between offline training and inference-time drafting.
DSpark~\cite{dspark} addresses the lack of intra-block dependency by introducing a lightweight sequential module and mitigates acceptance decay toward later draft positions. 
Nevertheless, the aforementioned methods largely retain context-dependent attention computation in the drafter, resulting in increasing computational overhead as the context length grows.
As a concurrent work, LongSpark~\cite{he2026longspark} tackles the long-context challenge by extracting fixed-size, multiscale context representations from the target model's verification pass, making drafting cost independent of prefix length. 

\subsection{Sparse Attention}
Sparse attention for LLMs has evolved from predefined sparsity patterns to content-adaptive selection. 
Longformer~\cite{longformer} combines local sliding-window attention with task-specific global attention, while Reformer employs~\cite{reformer} locality-sensitive hashing to reduce attention computation. 
More recent approaches introduce dynamic sparse selection: NSA~\cite{nsa} adopts a natively trainable hierarchical design that combines compression, selection, and sliding-window attention, supported by hardware-aware kernels; MoBA~\cite{moba} applies MoE-style top-k routing to dynamically select KV blocks for each query, enabling flexible transitions between sparse and full attention. 
At a finer granularity, DSA~\cite{dsa} introduces a lightweight indexer to select relevant KV entries for each query. 
However, adopting DSA requires a dense-pretrained checkpoint followed by a multi-stage training pipeline: the indexer is first trained with the backbone frozen, using aggregated full-attention distributions as supervision, after which the model and indexer are further trained to adapt to sparse attention. This additional training process introduces considerable complexity and requires auxiliary supervision and separate gradient optimization.

\section{Preliminary Analysis}
\subsection{Theoretical Speedup in Speculative Decoding}
Speculative decoding involves the collaborative operation of a draft model and a target model. 
At each iteration, the draft model propose $N$ candidate tokens, which are then verified in parallel by the target model.
The target model accepts the longest valid consecutive prefix of candidates, and generates one additional bonus token.

Following ~\cite{magicdec}, the average per-token latency could be formulated as 
\begin{equation}
    L = \frac{T_{\mathrm{propose}} + T_{\mathrm{verify}}}{\tau}
\end{equation}
where $T_{\mathrm{propose}}$ is the time taken by the draft model to propose the candidate tokens, $T_{\mathrm{verify}}$ is the time taken by the target model to verify the candidates and generate a bonus tokens, and $\tau \in [1, N+1]$ is the acceptance length in the iteration.

In a typical speculative decoding framework, the target model remains fixed, making the verification latency largely deterministic.
Therefor, reducing the average per-token latency requires two complementary strategies: (1) increasing the acceptance length $\tau$, and (2) reducing the drafting latency $T_{\mathrm{propose}}$.

\subsection{SWA in Drafter Harms Acceptance Length}
In practice, SWA is commonly adopted in draft models to reduce drafting latency $T_{\mathrm{propose}}$ in long-context scenarios by restricting attention computation to a local context window.
However, our experiments reveal that this efficiency gain comes at the cost of drafting quality.

To investigate the impact of SWA, we conduct an experiment in which full attention layers in the draft model are progressively replaced with SWA.
Specifically, we use a five-layer DSpark drafter for Qwen3-4B and gradually increase the number of layers employing SWA, measuring the resulting changes in acceptance length.

\begin{table}[t]
  \caption{Acceptance lengths under different hybrid proportions of full attention and SWA layers. The context window is 256 and all drafters are trained in two epochs.}
  \label{tab:pre_swa}
  \centering
  \small
  \setlength{\tabcolsep}{5.5pt}
    \begin{tabular}{c|ccc|c}
      \toprule
      Full:SWA & Math500 & HumanEval & Arena-Hard & \textbf{Total}$~\uparrow$ \\
      \midrule
      5 : 0  & 5.43 & 5.03 & 2.94 & \textbf{13.40} \\
      4 : 1  & 5.40 & 5.02 & 2.93 & \textbf{13.35} \\
      3 : 2  & 5.37 & 4.98 & 2.91 & \textbf{13.26} \\
      2 : 3  & 5.34 & 5.03 & 2.88 & \textbf{13.25} \\
      1 : 4  & 5.24 & 4.74 & 2.74 & \textbf{12.72} \\
      0 : 5  & 5.28 & 4.72 & 2.74 & \textbf{12.74} \\
      \bottomrule
    \end{tabular}
  \vskip -0.1in
\end{table}
As shown in Tab.~\ref{tab:pre_swa}, the acceptance length decreases progressively as the proportion of SWA layers increases.
When all attention layers are replaced with SWA, the aggregate acceptance length across the three representative benchmarks drops to 12.74, which is 0.66 lower than that of the full attention baseline, corresponding to an average reduction of 0.22 per benchmark.

\begin{table}[t]
  \caption{The impact of retaining sink tokens on acceptance length. Acceptance length degradation in SWA cannot be simply attributed to the attention sink.}
  \label{tab:pre_sink}
  \centering
  \small
  \setlength{\tabcolsep}{4.0pt}
    \begin{tabular}{cc|ccc|c}
      \toprule
      Hybrid & Sink & Math500 & HumanEval & Arena-Hard & \textbf{Total}~$\uparrow$ \\
      \midrule
        &  & 5.24 & 4.74 & 2.74 & \textbf{12.72} \\
      \multirow{-2}{*}{1 : 4} & $\surd$ & 5.29 & 4.64 & 2.73 & \textbf{12.66} \\
      \midrule
        &  & 5.28 & 4.72 & 2.74 & \textbf{12.74} \\
      \multirow{-2}{*}{0 : 5} & $\surd$ & 5.29 & 4.70 & 2.71 & \textbf{12.70} \\
      \bottomrule
    \end{tabular}
  \vskip -0.1in
\end{table}
Furthermore, we investigate whether the decline in acceptance length is related to the `Attention Sink' phenomenon~\cite{sink} in the draft model.
Inspired by StreamingLLM~\cite{streamingllm}, we retain not only the Key/Value pairs within the most recent context window but also those corresponding to the first 8 tokens in the sequence, which serve as sinks.
However, as shown in Tab.~\ref{tab:pre_sink}, incorporating sink tokens does not improve the acceptance length and may even lead to a further decrease.

SWA can be regarded as a fixed-pattern sparse attention mechanism that attends exclusively to the most recent context.
The observed performance degradation suggests that the most relevant context cannot be adequately captured by a fixed contiguous window at either the beginning or the end of the sequence.
This motivates us to explore a dynamic, fine-grained sparse attention mechanism specifically tailored to speculative decoding.

\section{DSparse}
\begin{figure*}[ht]
  \begin{center}
    \centerline{\includegraphics[width=\linewidth]{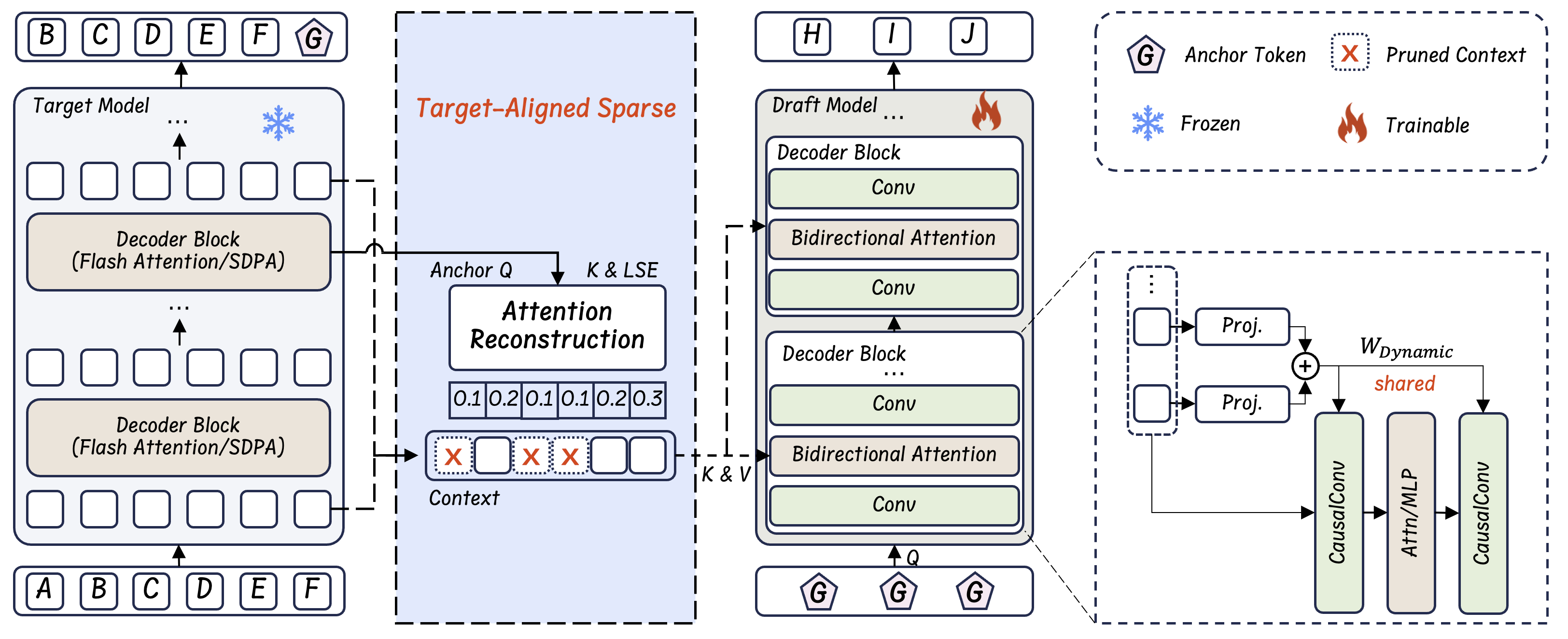}}
    \caption{
      Overview of the proposed target-aligned sparse drafting framework. The frozen target model provides the anchor query, keys, and log-sum-exp (LSE) statistics to reconstruct the attention distribution over historical tokens. The reconstructed attention scores are then used to select Top-$K$ context tokens, which serve as sparse keys and values for the trainable draft model. The drafter initializes its queries with the anchor token and incorporates FDCC around the bidirectional attention and MLP layer to enhance local information modeling. 
    }
    \label{fig:framework}
  \end{center}
\end{figure*}
\subsection{Target-aligned Sparsification}
Given a target model, we extract hidden states from selected attention blocks to construct the contextual features.
These context are concatenated along the feature dimension and subsequently compressed before being fed into the draft model, where they are incorporated into the Key/Value pairs.
Such context injection improves the alignment between the target and draft models, thereby increasing the acceptance length.
However, in long-context scenarios, injecting the full set of hidden states introduces substantial computational overhead for the draft model. 
To address this issue, we propose ``target-aligned sparsification" strategy, which leverages the attention weights of the target model to selectively retain the most relevant context for subsequent computation.

For a given attention layer, the attention weights are computed as follows:
\begin{equation}
Attention = \mathrm{Softmax}\left(
\frac{QK^\top}{\sqrt{d_k}} + M
\right),
\end{equation}
where $Q$ and $K$ denote the query and key, respectively, $d_k$ is the dimensionality of the keys, and $M$ is a causal mask that prevents each token from attending to future positions. 
Since the context is constructed from the hidden states of the target model, the attention weights computed within the target model are naturally aligned with the corresponding context feature. 
These attention weights provide a measure of the relevance of each context token to a given query, allowing us to directly leverage the target model's attention weights to guide context selection without introducing additional selection mechanisms.
In speculative decoding, we are primarily interested in how historical context contributes to anchor token, \textit{i.e.}, the last token in the sequence. 
Accordingly, we extract the last row of the attention matrix and select the hidden states corresponding to the Top-\(K\) highest attention scores, discarding the remaining ones to obtain a sparse context representation.

\subsection{Attention Reconstruction}
\begin{algorithm}[tb]
\caption{LSE-based Attention Map Reconstruction}
\label{alg:attention_reconstruction}
\begin{algorithmic}
    \STATE {\bfseries Input:} Anchor Query $\mathbf{Q}$, Key $\mathbf{K}$,
    LSE $\mathbf{L}$, scaling factor $\alpha$
    \STATE {\bfseries Output:} Attention map $\mathbf{A}$

    \FOR{each query index $i$}
        \FOR{each key index $j$}
            \STATE $s_{ij} \gets
            \alpha \cdot \mathbf{q}_i^\top \mathbf{k}_j$
            \IF{$(i,j)$ is valid under the attention mask}
                \STATE $A_{ij} \gets
                \exp(s_{ij} - L_i)$
            \ELSE
                \STATE $A_{i,j} \gets 0$
            \ENDIF
        \ENDFOR
    \ENDFOR

    \STATE \textbf{return} $\mathbf{A}$
\end{algorithmic}
\end{algorithm}

Most state-of-the-art LLM rely on highly optimized attention operators, such as FlashAttention~\cite{flashattention} or FlexAttention~\cite{flexattention}, to accelerate attention computation.
These operators typically employ a tiled computation strategy to minimize data movement between GPU SRAM and HBM. 
However, they generally avoid explicitly materializing or exposing the full attention matrix.
Although attention-based sparsification is conceptually appealing, directly applying it is challenging in practice due to the lack of readily accessible attention weights.
One possible alternative, inspired by DSA, is to introduce an additional indexer to estimate token relevance and identify the most important context tokens. 
However, this approach requires training an additional module, introducing extra training complexity.

To overcome these limitations, we introduce ``Attention Reconstruction", a simple and efficient post-attention reconstruction strategy compatible with Flash Attention.
Specifically, we reuse the query and key tensors, together with the scaling factor $\alpha = 1/\sqrt{d_k}$, and utilize the log-sum-exp (LSE) values returned by the attention operator to reconstruct the attention weights, as detailed in Algorithm~\ref{alg:attention_reconstruction}.
Here, for each query position $i$, the LSE is defined as
\begin{equation}
    L_i =
    \log\left(
    \sum_{t=1}^{N}
    \exp(\alpha \mathbf{q}_i^\top \mathbf{k}_t)
    \right).
\end{equation}
which serves as the normalization term in the softmax computation. Given the query and key tensors and the corresponding LSE values, the attention weights can be directly reconstructed as
\begin{equation}
    \hat{A}_{ij}
    =
    \exp\left(
    \alpha \mathbf{q}_i^\top \mathbf{k}_j - L_i
    \right),
\end{equation}
It can be proven that reconstructed weights are mathematically equivalent to those obtained from the standard softmax attention formulation.
Importantly, within Target-aligned Sparsification, we only require the attention weights corresponding to anchor queries. Therefore, we reconstruct only the corresponding rows of the attention matrix, avoiding the additional quadratic computation required to reconstruct the full attention matrix. 
Furthermore, conventional unfused attention implementations in PyTorch may incur considerable overhead from separate masking and softmax operations, as well as the associated intermediate memory accesses.
By reusing the intermediate statistics provided by the optmized attention operator, our reconstruction avoids materializing the full masked attention matrix or invoking a separate full-matrix softmax operation. 
This design minimizes additional kernel launches and memory accesses, ensuring efficient integration with FlashAttention.

A seemingly simpler alternative is to directly select the top-$K$ indices based on the score $QK^\top$, without explicitly computing the softmax normalization. 
For a single attention head, this is mathematically valid because the softmax function is strictly monotonically increasing and therefore preserves the relative ordering of attention scores.
However, this equivalence does not necessarily hold in multi-head attention architectures, such as Multi-Head Attention (MHA) and Grouped-Query Attention (GQA).
In these architectures, attention weights from multiple heads need to be aggregated, \textit{e.g.}, through averaging, before determining token relevance. 
Since the aggregation is performed after softmax normalization, the resulting ranking can differ from that obtained by directly ranking the raw scores. 
Consequently, selecting top-\(K\) tokens based solely on \(QK^\top\) may yield different results from selecting them based on the aggregated attention weights. 
Our subsequent experiments further demonstrate that this simplified approach is suboptimal.
\begin{proposition}
Given the query $\mathbf{Q}$, key $\mathbf{K}$, and
the corresponding log-sum-exp (LSE) values $\mathbf{L}$
computed by FlashAttention, the attention map can be
exactly reconstructed as
\begin{equation}
    \hat{A}_{ij}
    =
    \exp\left(
    \alpha \mathbf{q}_i^\top \mathbf{k}_j - L_i
    \right),
\end{equation}
where $\alpha = 1/\sqrt{d_k}$ is the attention scaling factor.
\end{proposition}

\begin{proof}
According to the definition of softmax attention,
\begin{equation}
    A_{ij}
    =
    \frac{
    \exp(\alpha \mathbf{q}_i^\top \mathbf{k}_j)
    }{
    \sum_{t=1}^{N}
    \exp(\alpha \mathbf{q}_i^\top \mathbf{k}_t)
    }.
\end{equation}
Meanwhile, FlashAttention computes the LSE for each
query as
\begin{equation}
    L_i =
    \log\left(
    \sum_{t=1}^{N}
    \exp(\alpha \mathbf{q}_i^\top \mathbf{k}_t)
    \right).
\end{equation}
Substituting the LSE into the reconstruction formula
yields
\begin{align}
    \hat{A}_{ij}
    &= \exp\left(
    \alpha \mathbf{q}_i^\top \mathbf{k}_j - L_i
    \right) \\
    &= \frac{
    \exp(\alpha \mathbf{q}_i^\top \mathbf{k}_j)
    }{
    \sum_{t=1}^{N}
    \exp(\alpha \mathbf{q}_i^\top \mathbf{k}_t)
    } \\
    &= A_{ij}.
\end{align}
Therefore, $\hat{\mathbf{A}}=\mathbf{A}$.
\end{proof}

\subsection{Local Enhancement within Block}
Attention layers typically serve two complementary roles: (1) retrieving and associating information from long-range context, and (2) modeling local dependencies among neighboring tokens. 
To better exploit the global context retrieval capability of sparse attention, we enhance local modeling within the draft model, allowing it to better capture local dependencies.

\textbf{Query Initiation with Anchor Token.} 
In a typical speculative decoding framework, the first query in a block is initialized using the last prediction token from the target model, referred to as the ``anchor token", providing an effective starting point for subsequent token.
The remaining queries, however, are typically initialized with the embedding of a rarely used token in the vocabulary, commonly referred to as the ``mask token".
Previous studies~\cite{InfoPrompt,prefix,collaborative} have shown that initializing continuous optimization with embeddings from coherent natural-language sequences provides informative priors and can facilitate optimization compared with initialization from semantically unrelated tokens.
Motivated by this observation, we use the anchor token to initialize all queries within a block. 
This strategy provides more informative initial representations for subsequent prediction, thereby improving the acceptance length.

\textbf{Fully Dynamic Causal Convolution.} 
Following~\cite{dflash2}, short convolutions can help mitigate suffix decay within a draft block.
Inspired by Dynamic Short Conv~\cite{dynamicshortconv} and Convolution for LLM~\cite{convllm}, we insert Fully Dynamic Causal Convolution (FDCC) between the attention and MLP layers.
Unlike these approaches, we share the dynamic weights between the pre-conv and post-conv to reduce the number of parameters. Furthermore, we incorporate information from preceding tokens into the dynamic weights through a projection layer, allowing the convolution kernels to adapt to the local context.
The resulting FDCC is formulated as:
\begin{equation}
    W_{Dynamic,T} = \sum_{t=1}^{T}Proj_{t}\times X_{t}
\end{equation}
\begin{equation}
    O_{pre/post} = \sum_{t=1}^{T}(W_{Dynamic,t} + W_{Base_{pre/post}})\times X_{t}
\end{equation}
where $T$ denotes the convolution length, $X_t$ denotes the input at position $t$, and $W_{Base_{pre/post}}$ represents the base convolution weights for the pre-conv and post-conv, respectively.
Our ablation studies show that, under the same parameter budget, the proposed FDCC achieves better performance than the two-tap convolution used in DFlash-2~\cite{dflash2}.
 
\section{Experiments}
\subsection{Experimental Setup}
\textbf{Implementation.}
Following the common practice, we choose two target models including Qwen3-4B and Qwen3-8B~\cite{qwen3}.
For each target model, we train two representative parallel draft models DFlash and DSpark, with three different attention mechanisms, including (1) Full Attention (2) SWA and (3) DSparse.
Furthermore, we extend the proposed method into two tiers: (1) DSparse, which directly inherits the weights of the original full-attention drafter and sparsifies the context in a training-free manner, without incorporating local enhancement; and (2) DSparse+, which introduces local enhancement and trains the drafter from scratch.
We commonly employ five-layer draft models with block size of 7, and train them for 10 epochs on the same dataset.
For SWA, DSparse, and DSparse+, we set the context window to 256 to ensure a fair comparison.
Therefore, the comparison on the same benchmarks is entirely fair.
In the ablation study, we use Qwen3-4B as the target model and train the DSpark drafter for 2 epochs on the whole dataset.

\textbf{Training Data.}
Following DSpark and LongSpark, we train the drafter with SWA and DSparse+ on the Open-PerfectBlend dataset, which includes about 1.35 million instruction-tuning samples: chat (17.6\%), math (39.4\%), code (38.9\%) and instruction-following data(4.1\%). 
We also regenerate all responses with the corresponding target model based on the prompt in Open-PerfectBlend.

\textbf{Evaluation.}
We report the acceptance length on nine common benchmarks spanning three domains: (1) Mathematical Reasoning, including GSM8K~\cite{gsm8k}, MATH500~\cite{math500}, and AIME25~\cite{aime}; (2) Code Generation including MBPP~\cite{mbpp}, HumanEval~\cite{humaneval}, and Live-CodeBench~\cite{livecodebench}; (3) Daily Chat, including MT-Bench~\cite{mtbench}, Alpaca~\cite{alpaca}, and Arena-Hard~\cite{arena-hard}.
To further demonstrate the performance on long-context tasks, we also evaluate the acceptance length, time per output token (TPOT) and the corresponding speedup ratio on CodeSpan and HELMET (ICL task).
During the evaluation, we set the temperature $T = 1$.
All evaluations are conducted on a single Nvidia H100 GPU.

\subsection{Main Results}
\textbf{Comparison with LongSpark.}
\begin{table*}[t]
    \centering
    \caption{\textbf{Main speculative decoding results.}
    We report accepted length $\tau$ for different target models and domains.
    }
    \label{tab:comparison_longspark}
    \resizebox{\linewidth}{!}{
    \begin{tabular}{cccccccccccc}
        \toprule
        \multirow{2}{*}{Target} & \multirow{2}{*}{Method}
        & \multicolumn{3}{c}{Math}
        & \multicolumn{3}{c}{Code}
        & \multicolumn{2}{c}{Chat} 
        & \multirow{2}{*}{Total} \\
        \cmidrule(lr){3-5}
        \cmidrule(lr){6-8}
        \cmidrule(lr){9-10}
        & & GSM8K & MATH & AIME25
          & MBPP & HumanEval & LCB
          & MT-Bench & Alpaca & \\
        \midrule

        \multirow{3.0}{*}{Qwen3-4B}
        & LongSpark & 5.90 & 5.52 & 4.67 & 5.01 & 5.12 & 4.63 & 3.52 & 3.46 & 37.83 \\
        & DSparse & 6.05 & 5.62 & 4.71 & 5.11 & 5.31 & 4.84 & 3.58 & 3.49 & 38.71 \\
        & DSparse+ & \textbf{6.19} & \textbf{5.77} & \textbf{4.91} & \textbf{5.23} & \textbf{5.53} & \textbf{4.98} & \textbf{3.76} & \textbf{3.62} & \textbf{39.99} \\
        \midrule

        \multirow{3.0}{*}{Qwen3-8B}
        & LongSpark & 5.93 & 5.57 & 4.72 & 5.03 & 5.16 & 4.83 & 3.53 & 3.46 & 38.23 \\
        & DSparse & 6.13 & 5.72 & 4.98 & 5.15 & 5.42 & 5.07 & 3.61 & 3.54 & 39.62 \\
        & DSparse+ & \textbf{6.24} & \textbf{5.80} & \textbf{5.06} & \textbf{5.28} & \textbf{5.59} & \textbf{5.18} & \textbf{3.75} & \textbf{3.64} & \textbf{40.54} \\
        \bottomrule
    \end{tabular}
    }
\end{table*}
We evaluate DSparse and DSparse+ using Qwen3-4B and Qwen3-8B as target models, with DSpark as the drafter. 
Since LongSpark is also built upon DSpark, the comparison provides a fair evaluation.  
As shown in Table~\ref{tab:comparison_longspark}, DSparse consistently outperforms LongSpark across all eight benchmarks and both target models, despite requiring no additional fine-tuning, whereas LongSpark undergoes a complete training process.
Specifically, DSparse improves the total accepted length from 37.83 to 38.71 (2.33\%) with Qwen3-4B, and from 38.23 to 39.62 (3.63\%) with Qwen3-8B. 
These results demonstrate that our sparsification strategy can effectively improve drafting performance while preserving the original full-attention weights without additional fine-tuning.
Furthermore, DSparse+ consistently achieves higher accepted lengths than DSparse across all benchmarks.
By incorporating local enhancement and undergoing the same training procedure under identical datasets and configurations, DSparse+ further increases the total accepted length to 39.99 and 40.54 for Qwen3-4B and Qwen3-8B.
Compared with LongSpark, DSparse+ achieves overall improvements of 5.71\% and 6.04\% on the two target models, respectively. 

\textbf{Comparison with other attention mechanisms.}
\begin{table*}[t]
    \centering
    \caption{\textbf{Main speculative decoding results.}
    We report accepted length $\tau$ for different target models and domains.}
    \label{tab:main_speculative_decoding}
    \resizebox{\linewidth}{!}{
    \begin{tabular}{ccccccccccccc}
        \toprule
        \multirow{2}{*}{Target} & \multirow{2}{*}{Drafter} & \multirow{2}{*}{Attn}
        & \multicolumn{3}{c}{Math}
        & \multicolumn{3}{c}{Code}
        & \multicolumn{3}{c}{Chat} 
        & \multirow{2}{*}{Total} \\
        \cmidrule(lr){4-6}
        \cmidrule(lr){7-9}
        \cmidrule(lr){10-12}
        & & & GSM8K & MATH & AIME25
          & MBPP & HumanEval & LCB
          & MT-Bench & Alpaca & Arena-Hard & \\
        \midrule

        \multirow{6}{*}{Qwen3-4B}
        & \multirow{3}{*}{DFlash} & Full & 5.40 & 4.85 & 4.15 & 4.40 & 4.74 & 4.18 & 3.07 & 2.96 & 2.83 & 36.58\\
        & & SWA & 5.34 & 4.82 & 3.91 & 4.47 & 4.54 & 4.16 & 3.08 & 2.99 & 2.70 & 36.01 \\
        & & DSparse+ & \textbf{5.52} & \textbf{4.94} & \textbf{4.17} & \textbf{4.55} & \textbf{4.86} & \textbf{4.45} & \textbf{3.20} & \textbf{3.07} & \textbf{2.94} & \textbf{37.7} \\
        \cmidrule(lr){2-13}
        & \multirow{3}{*}{DSpark} & Full & 6.11 & 5.70 & 4.89 & 5.13 & 5.38 & 4.86 & 3.64 & 3.54 & 3.29 & 42.54 \\
        & & SWA & 5.93 & 5.35 & 4.42 & 5.01 & 4.74 & 4.53 & 3.45 & 3.38 & 3.10 & 39.91 \\
        & & DSparse+ & \textbf{6.19} & \textbf{5.77} & \textbf{4.91} & \textbf{5.23} & \textbf{5.53} & \textbf{4.98} & \textbf{3.76} & \textbf{3.62} & \textbf{3.36} & \textbf{43.35} \\
        \midrule

        \multirow{6}{*}{Qwen3-8B}
        & \multirow{3}{*}{DFlash} & Full & 5.33 & 4.91 & 4.07 & 4.36 & 4.64 & 4.39 & 3.11 & 2.98 & 2.81 & 36.6 \\
        & & SWA & 5.37 & 4.84 & 4.02 & 4.42 & 4.55 & 4.36 & 3.07 & 3.00 & 2.67 & 36.3 \\
        & & DSparse+ & \textbf{5.52} & \textbf{5.00} & \textbf{4.09} & \textbf{4.51} & \textbf{4.76} & \textbf{4.67} & \textbf{3.19} & \textbf{3.07} & \textbf{2.88} & \textbf{37.69} \\
        \cmidrule(lr){2-13}
        & \multirow{3}{*}{DSpark} & Full & 6.17 & 5.78 & 5.01 & 5.16 & 5.52 & 5.17 & 3.72 & 3.58 & 3.21 & 43.32 \\
        & & SWA & 6.01 & 5.46 & 4.57 & 5.08 & 4.86 & 4.79 & 3.51 & 3.45 & 3.06 & 40.79\\
        & & DSparse+ & \textbf{6.24} & \textbf{5.80} & \textbf{5.06} & \textbf{5.28} & \textbf{5.59} & \textbf{5.18} & \textbf{3.75} & \textbf{3.64} & \textbf{3.26} & \textbf{43.8} \\
        \bottomrule
    \end{tabular}
    }
\end{table*}
We further evaluate DSparse+ with two different drafters, DFlash and DSpark, and compare it against Full Attention and SWA under both Qwen3-4B and Qwen3-8B target models. 
As shown in Table~\ref{tab:main_speculative_decoding}, DSparse+ consistently achieves higher accepted lengths than SWA across all evaluated settings, demonstrating the effectiveness of our sparsification strategy in retaining useful long-range context. 
Notably, DSparse+ also outperforms Full Attention across all benchmarks for both drafters and target model scales. 
For DFlash, DSparse+ improves the total accepted length over Full Attention from 36.58 to 37.70 (3.06\%) with Qwen3-4B, and from 36.60 to 37.69 (2.98\%) with Qwen3-8B. 
The improvements are also consistent with DSpark, where DSparse+ increases the total accepted length from 42.54 to 43.35 (1.90\%) and from 43.32 to 43.80 (1.11\%) for Qwen3-4B and Qwen3-8B, respectively. 
In contrast, SWA generally leads to a noticeable degradation in accepted length, particularly with DSpark, suggesting that restricting attention to a fixed local window may discard useful contextual information for parallel drafting. 
These results demonstrate that DSparse+ provides a more effective attention pattern than both Full Attention and SWA for parallel speculative decoding, with consistent benefits across different drafter architectures and target model scales.

\textbf{Speedup evaluation on long-context task.}
\begin{table}[t]
    \centering
    \caption{\textbf{Speedup comparison on long-context task.}
    We report accepted length $\tau$, speedup ratio $\alpha$ and decoding speed TPOT/ms.
    Qwen3-8B is target model and DSpark is draft model.
    }
    \label{tab:comparison_speedup}
    \resizebox{\linewidth}{!}{
    \begin{tabular}{ccccccc}
        \toprule
        \multirow{2}{*}{Method}
        & \multicolumn{3}{c}{CodeSpan}
        & \multicolumn{3}{c}{HELMET-ICL}
        \\
        \cmidrule(lr){2-4}
        \cmidrule(lr){5-7}
        & $\tau$ & TPOT & $\alpha$ & $\tau$ & TPOT & $\alpha$ \\
        \midrule
        Qwen3-8B  & -    & 9.64  & 1.0x  & -    & 9.47  & 1.0x  \\
        Full-Attn & 2.97 & 11.29 & 0.85x & 2.82 & 11.35 & 0.83x \\
        SWA       & 2.47 & 4.96  & 1.94x & 2.97 & 4.07  & 2.33x \\
        DSparse   & 2.77 & 4.45  & 2.17x & 3.00 & 4.06  & 2.33x \\
        DSparse+  & \textbf{3.27} & \textbf{3.87}  & \textbf{2.49x} & \textbf{3.25} & \textbf{3.93}  & \textbf{2.41x} \\
        \bottomrule
    \end{tabular}
    }
    \vskip -0.1in
\end{table}
We further evaluate DSparse and DSparse+ on long-context tasks using DSpark as the drafter. 
We extend the context length of the Qwen3-8B target model to 128K using YaRN~\cite{yarn} and measure the accepted length, decoding speed, and speedup ratio under single concurrency on CodeSpan~\cite{he2026longspark} and HELMET-ICL~\cite{helmet}.
As shown in Table 5, Full Attention achieves relatively high accepted lengths, but incurs substantial attention computation overhead, resulting in TPOT values higher than those of the target model alone and speedup ratios below 1.0× on both benchmarks. This indicates that simply maintaining a high acceptance length is insufficient for accelerating long-context speculative decoding, highlighting the necessity of attention sparsification in the drafter. We also compare against SWA, which undergoes the full training process rather than simply restricting the attention window in a training-free manner. While SWA substantially reduces decoding latency, it compromises the accepted length, particularly on CodeSpan. In contrast, DSparse achieves a better balance between acceptance length and decoding efficiency, outperforming SWA in accepted length on both benchmarks while achieving comparable or lower TPOT. More importantly, DSparse+ further improves both metrics, achieving the highest accepted lengths of 3.27 and 3.25, together with the lowest TPOT values of 3.87 and 3.93 on CodeSpan and HELMET-ICL, respectively. Consequently, DSparse+ achieves speedups of 2.49× and 2.41×, respectively. These results demonstrate that our approach effectively balances drafting accuracy and computational efficiency, making it particularly suitable for long-context speculative decoding.

\subsection{Ablation Study}
\begin{table}[!ht]
\centering
\caption{Ablation studies. Qwen3-4B is the target model and DSpark is the draft model. All drafters are trained with 2 epochs.}
\begin{subtable}[t]{1.0\linewidth}
  \caption{Ablation studies of components.}
  \label{tab:ablation_component}
  \centering
  \small
  \setlength{\tabcolsep}{7.0pt}
    \begin{tabular}{c|ccc|c}
      \toprule
      Component & Math & Code & Chat & \textbf{Total}$~\uparrow$ \\
      \midrule
      DSpark  & 15.85 & 14.38 & 9.22 & \textbf{39.45} \\
      SWA  & 15.45 & 13.95 & 8.99 & \textbf{38.39} \\
      \midrule
      + Target-aligned Sparse  & 15.78 & 14.41 & 9.21 & \textbf{39.40} \\
      + Query Init w/ Anchor  & 15.93 & 14.31 & 9.22 & \textbf{39.46} \\
      + FDCC  & 16.29 & 14.56 & 9.42 & \textbf{40.27} \\
      \bottomrule
    \end{tabular}
  \vspace{0.2em}
\end{subtable}
\begin{subtable}[t]{1.0\linewidth}
  \caption{Ablation study on the selection of the target model's attention layer for context sparsification.}
  \label{tab:ablation_attn_idx}
  \centering
  \small
  \setlength{\tabcolsep}{10.5pt}
    \begin{tabular}{c|ccc|c}
      \toprule
      Attn IDx & Math & Code & Chat & \textbf{Total}$~\uparrow$ \\
      \midrule
      9  & 15.66 & 14.28 & 9.12 & \textbf{39.06} \\
      17  & 15.74 & 14.33 & 9.21 & \textbf{39.28} \\
      25  & 15.78 & 14.41 & 9.21 & \textbf{39.40} \\
      33  & 15.80 & 14.35 & 9.19 & \textbf{39.34} \\
      average  & 15.89 & 14.31 & 9.18 & \textbf{39.38} \\
      \bottomrule
    \end{tabular}
  \vspace{0.2em}
\end{subtable}
\begin{subtable}[t]{1.0\linewidth}
  \caption{Comparison of different attention reconstruction strategies for Top-K context selection. We compare explicit attention computation (Manual), direct Top-K selection based on query-key dot products, and our LSE-based attention reconstruction method.}
  \label{tab:ablation_attn_reconstruction}
  \centering
  \small
  \setlength{\tabcolsep}{10.5pt}
    \begin{tabular}{c|ccc|c}
      \toprule
      Attn Recon & Math & Code & Chat & \textbf{Total}$~\uparrow$ \\
      \midrule
      manually & 15.78 & 14.41 & 9.21 & \textbf{39.40} \\
      Top-K($\mathbf{q}^\top \mathbf{k}$)  & 15.67 & 14.32 & 9.15 & \textbf{39.14} \\
      ours  & 15.78 & 14.41 & 9.21 & \textbf{39.40} \\
      \bottomrule
    \end{tabular}
  \vspace{0.2em}
\end{subtable}
\begin{subtable}[t]{1.0\linewidth}
  \caption{Comparison of local convolution designs under the same parameter budget. We compare our FDCC with the two-tap convolution adopted in ~\cite{dflash2}.}
  \label{tab:ablation_conv}
  \centering
  \small
  \setlength{\tabcolsep}{10.5pt}
    \begin{tabular}{c|ccc|c}
      \toprule
      Local Conv & Math & Code & Chat & \textbf{Total}$~\uparrow$ \\
      \midrule
      Two-Tap  & 16.1 & 14.58 & 9.41 & \textbf{40.09} \\
      Ours  & 16.29 & 14.56 & 9.42 & \textbf{40.27} \\
      \bottomrule
    \end{tabular}
\end{subtable}
\vskip -0.2in
\end{table}
\textbf{Key Components.}
We conduct ablation experiments on Qwen3-4B to evaluate the effectiveness of our key components.
As shown in Table~\ref{tab:ablation_component}, replacing Full Attention with SWA reduces the total score from 39.45 to 38.39. Target-aligned sparsification recovers most of this degradation, achieving 39.40, highlighting the importance of leveraging the target model's attention distribution to identify informative historical tokens. 
Anchor-based query initialization further improves the score to 39.46 without introducing additional parameters or computational overhead. Finally, incorporating FDCC raises the total score to 40.27, with consistent improvements across Math, Code, and Chat.

\textbf{Attention Layer index.}
We investigate the impact of different target model layers on attention reconstruction and context selection. 
As shown in Table~\ref{tab:ablation_attn_idx}, Layer 25 achieves the best overall score of 39.40, indicating the importance of selecting an appropriate layer for context sparsification. 
We also evaluate averaging attention distributions from five layers before Top-K selection. 
However, this strategy yields a slightly lower overall score of 39.38 despite improving Math, while introducing additional computational overhead. 
Therefore, we select Layer 25 for attention reconstruction in our main experiments, considering both performance and efficiency.

\textbf{Attention Reconstruction}
We compare different strategies for reconstructing attention scores for Top-K context selection. As shown in Table~\ref{tab:ablation_attn_reconstruction}, directly ranking tokens by raw query-key scores $\mathbf{q}^\top\mathbf{k}$ reduces the total score from 39.40 to 39.14. Although raw scores preserve the ranking of normalized attention probabilities within a single head, this equivalence does not necessarily hold in multi-head attention, where independently normalized attention weights are aggregated across heads. In contrast, our LSE-based reconstruction achieves identical downstream results to explicit attention computation across all three tasks, verifying its ability to accurately recover normalized attention probabilities. Moreover, it avoids explicitly computing and materializing the attention matrix, reducing the associated computational and data movement overhead. These results demonstrate that our method provides an efficient and accurate solution for attention reconstruction.

\textbf{Comparison with two-tap conv.}
We compare our proposed FDCC with the two-tap convolution adopted in ~\cite{dflash2} under the same parameter budget. As shown in Table ~\ref{tab:ablation_conv}, our method achieves a total score of 40.27, outperforming the two-tap convolution by 0.18 points. In particular, it yields a notable improvement of 0.19 on Math, while maintaining comparable performance on Code and Chat.
Our design introduces two improvements. First, we share the dynamic weights between the pre-convolution and post-convolution, reducing the number of parameters required by the dynamic convolution components. Second, instead of predicting dynamic weights solely from the current token, we incorporate information from all tokens within the convolution window through a projection layer. This allows the convolution kernels to adapt to the local context and capture richer local dependencies. The improved overall performance under the same parameter budget demonstrates the effectiveness of FDCC.

\section{Conclusion}
In this work, we propose DSparse, a target-aligned sparse attention mechanism for efficient parallel speculative decoding. To address the increasing drafting overhead in long-context scenarios, DSparse leverages attention information already computed by the target model to identify and retain the most relevant historical context. 
We introduced an attention reconstruction strategy that accurately recovers attention weights from the query, key, and LSE statistics provided by efficient attention operators. 
This enables accurate Top-K context selection while avoiding the materialization of the full attention matrix. 
Extensive experiments on DFlash and DSpark demonstrate the effectiveness.
DSparse consistently outperforms SWA and LongSpark in acceptance length, while DSparse+ even surpassing the native full-attention baseline. 
On long-context benchmarks, DSparse also achieves substantial speedups while maintaining high acceptance lengths.
These results highlight the potential of target-aligned sparsification as an effective approach to accelerating parallel speculative decoding in long-context scenarios.

\nocite{langley00}

\bibliography{example_paper}
\bibliographystyle{icml2026}

\end{document}